\documentclass[sigconf, nonacm]{acmart}

\usepackage{enumitem}
\usepackage{multirow}
\usepackage{array}
\usepackage{xcolor}
\usepackage{breqn}  
\usepackage{amsmath} 
\DeclareMathOperator{\softplus}{softplus}
\usepackage{pifont}

\newcommand{\cmark}{\textcolor{green!70!black}{\ding{51}}}
\newcommand{\xmark}{\textcolor{red}{\ding{55}}}

\renewcommand\footnotetextcopyrightpermission[1]{} 

\AtBeginDocument{%
  }

\setcopyright{acmlicensed}
\copyrightyear{2018}
\acmYear{2018}
\acmDOI{XXXXXXX.XXXXXXX}
\acmConference[www'2026]{Make sure to enter the correct
  conference title from your rights confirmation email}{June 03--05,
  2018}{Woodstock, NY}
\acmISBN{978-1-4503-XXXX-X/2018/06}

\begin{document}

\title{DR-Detect: Distributionally Robust Optimization for Machine-Generated Text Detection}

\author{Zhe Luo}
\affiliation{%
  \institution{Sun Yat-sen University}
  \state{Guangzhou}
  \country{China}
}
\email{luozh97@mail2.sysu.edu.cn}

\author{Di Wu}
\affiliation{%
  \institution{Sun Yat-sen University}
  \state{Guangzhou}
  \country{China}}
\email{wudi27@mail.sysu.edu.cn}

\author{Xuezheng Liu}
\affiliation{%
  \institution{Sun Yat-sen University}
  \state{Guangzhou}
  \country{China}
}

\author{Miao Hu}
\affiliation{%
  \institution{Sun Yat-sen University}
  \state{Guangzhou}
  \country{China}}

\author{Guocong Quan}
\affiliation{%
  \institution{Sun Yat-sen University}
  \state{Guangzhou}
  \country{China}}

\renewcommand{\shortauthors}{Trovato et al.}

\begin{abstract}
The growing use of large language models to create social media content highlights the need for machine-generated text detectors that remain effective across varying distributions. However, existing training-based detectors often struggle to generalize beyond their training distribution, with substantial performance drops under distribution shift. To address this limitation, we propose \textbf{DR-Detect}, a detection method based on \textbf{ Constrained Distributionally Robust Optimization (CDRO)}. CDRO models the worst-case risks for human-written and machine-generated text within separate KL uncertainty sets to formulate a constrained robust risk minimization objective. We optimize this objective by combining KL-constrained inner maximization with primal--dual updates to improve generalization and robustness under distribution shift. To evaluate generalization under such shifts, we construct \textbf{M3GT-Bench}, which spans four languages, six domains, and eight model families, with generation, polishing, and rewriting tasks evaluated across five text-length settings and four types of attack. Experiments on M3GT-Bench demonstrate improved generalization across diverse distribution shifts, with DR-Detect achieving an absolute improvement of 14.3\% in average TPR@5\% over the strongest baseline. 


\end{abstract}





\maketitle

\section{Introduction}
Large language models (LLMs) are widely used to create social media content, from generating posts to polishing and rewriting human-written text (HWT). While these capabilities make content production more efficient, they also make it harder to identify the source of a text by allowing machine contributions at different stages of writing. Machine-generated text (MGT) may be produced entirely by an LLM or derived from HWT through polishing or rewriting, making the extent of LLM involvement difficult to establish. Therefore, detectors supporting content moderation, provenance assessment, and academic integrity must account for both directly generated and LLM-revised text. Beyond this diversity in how text is produced, distributional differences in social media content can alter the statistical cues on which detectors rely. Therefore, detectors must generalize under distribution shift to maintain reliable and consistent detection performance~\cite{cheng2025beyond, qazi2024gpt}.

\begin{figure}[t!]
  \centering
  \includegraphics[width=\linewidth]{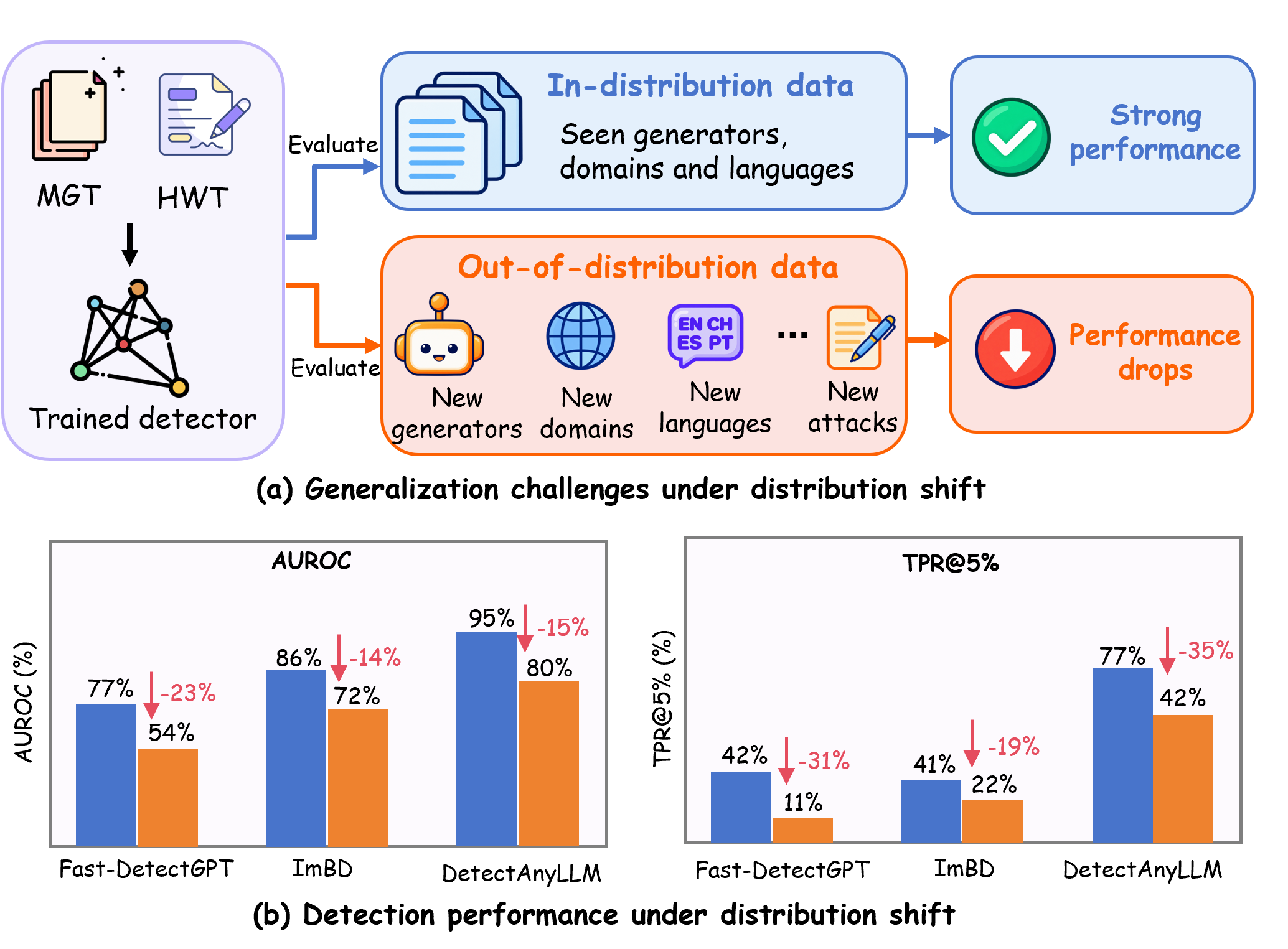}
  \caption{Performance drops under distribution shift. (a) illustrates generalization from in-distribution to out-of-distribution data. (b) compares representative detectors by AUROC and TPR@5\% on in-distribution (blue) and out-of-distribution (orange) data. Red arrows indicate drops.}
  \label{fig1}
\vspace{-0.4cm}
\end{figure}

Existing training-based detectors~\cite{chen2025imitate, fu2025detectanyllm} typically perform well on data resembling their training distribution. However, texts encountered in real-world applications may come from unseen domains, languages, or generators, introducing distribution shifts that weaken the reliability of learned statistical patterns. As a result, strong performance on familiar distributions may not translate into effective and reliable detection of such texts. As shown in Figure~\ref{fig1}, representative detectors experience substantial out-of-distribution declines in both AUROC and TPR@5\%, with larger absolute reductions in the latter. This gap between in-distribution and out-of-distribution performance motivates optimizing detectors with explicit consideration of distributional uncertainty.

Distributionally robust optimization (DRO) accounts for distributional uncertainty by minimizing the worst-case risk within an uncertainty set around a nominal distribution~\cite{duchi2020learningmodelsuniformperformance, xu2025robust}. Building on this, we propose \textbf{DR-Detect}, a method for machine-generated text detection (MGTD) based on a \textbf{Constrained Distributionally Robust Optimization (CDRO)} objective. CDRO models distributional uncertainty in HWT and MGT through separate KL-divergence-constrained uncertainty sets and evaluates the worst-case risk for each class. It then minimizes the robust surrogate false-negative risk on MGT while constraining the robust surrogate false-positive risk on HWT. To optimize this objective, we combine KL-constrained inner maximization with primal–dual updates, aiming to improve detector generalization under distribution shift.

To evaluate generalization across diverse distribution shifts, we construct \textbf{M3GT-Bench}, covering four languages, six domains, and eight model families. It combines generation, polishing, and rewriting tasks with five text-length settings and four types of attack, providing a unified basis for systematically assessing detector generalization and robustness. Extensive experimental evaluation on this benchmark shows that DR-Detect achieves an absolute improvement of 14.3\% in average TPR@5\% over the strongest baseline. The absolute gains are particularly pronounced in cross-task and cross-generator evaluations, reaching 24.4\% and 15.5\%, respectively. 

Our main contributions are as follows:
\begin{itemize} [leftmargin=*]
\item We propose \textbf{DR-Detect}, an MGTD method based on \textbf{CDRO}. It models distributional uncertainty separately for HWT and MGT within KL constraints and optimizes the resulting constrained worst-case risk objective through primal–dual updates to improve generalization and robustness under distribution shift.
\item We introduce \textbf{M3GT-Bench}, a benchmark spanning four languages, six domains, and eight model families. It covers generation, polishing, and rewriting tasks across five text-length settings and four types of attack, providing a basis for evaluating generalization and robustness under distribution shifts.
\item We conduct extensive evaluations of DR-Detect under diverse distribution shifts to assess its generalization and robustness. Averaged across the three tasks, its TPR@5\% achieves absolute gains of 24.1\% and 24.4\% over the strongest baseline on the Seen-Generator and Unseen-Generator test sets, respectively.
\end{itemize}

\begin{figure*}[h!]
  \centering
  \includegraphics[width=\linewidth]{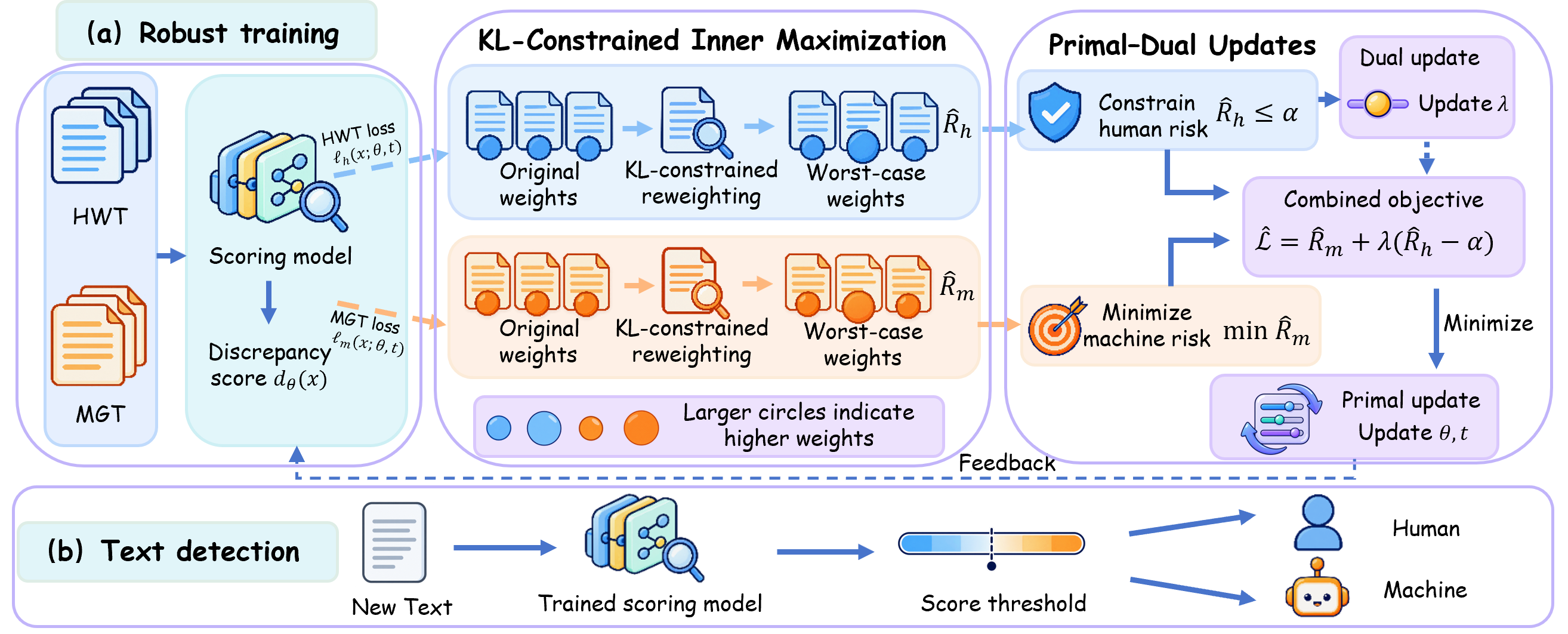}
  \caption{Overview of DR-Detect. (a) Robust training: discrepancy scores are computed for HWT and MGT to obtain class-specific losses. KL-constrained inner maximization then yields their worst-case risks, followed by primal–dual updates to optimize the detector under the CDRO objective. (b) Text detection: input texts are classified as HWT or MGT based on their discrepancy scores. Blue and orange denote HWT and MGT, respectively; circle size indicates sample weight.}
  \label{fig2}
\end{figure*}

\section{Related Work}
\subsection{Zero-Shot Detectors}
Zero-shot detectors distinguish machine-generated text (MGT) and human-written text (HWT) by exploiting statistical signatures of a generator or a proxy language model, without requiring labeled target-domain data. Early approaches rely on token-level predictive statistics: GLTR~\cite{gehrmann-etal-2019-gltr} uses rank information under a language model’s predictive distribution, while LRR~\cite{su2023detectllm} combines likelihood and rank signals into a detection score. Subsequent work shifts toward curvature-based criteria. DetectGPT~\cite{mitchell2023detectgpt} estimates log-probability curvature by comparing a text against perturbed variants, and Fast-DetectGPT~\cite{bao2023fast} reduces the computational cost of this procedure through conditional probability approximations that avoid re-evaluation of each perturbed sequence. Binoculars~\cite{hans2024spotting} takes a complementary route by contrasting the predictions of two language models, removing the need for access to the target generator. Recent studies~\cite{pmlr-v306-guo26w, han2026moreunderstandingtokenfiltering} further examine the contribution of tokens via uncertainty estimation and token filtering, and analyze how detection performance depends on the choice of proxy model. Although these methods~\cite{han2026moreunderstandingtokenfiltering, ma-etal-2026-zero} require no task-specific training, their dependence on statistics leaves them vulnerable to distributional shifts across generators, domains, and languages.

\subsection{Training-Based Detectors}
Training-based detectors train supervised classifiers or adapt LLM scores using labeled MGT and HWT. A common strategy is to fine-tune pretrained encoders such as RoBERTa~\cite{liu2019roberta}, though strong in-distribution accuracy frequently fails to generalize to unseen generators or domains. To improve robustness, RADAR~\cite{DBLP:conf/nips/HuCH23} employs adversarial generator–discriminator training, while REACT~\cite{duan2026} alternates between a humanization attacker and a few-shot detector to counter adversarial rewriting. Other methods~\cite{pu-etal-2026-breaking, ren2026hitting} disentangle detection-relevant semantics from generator-specific features or perform test-time adaptation using unlabeled samples. Statistical scoring models are also adapted for detection. ImBD~\cite{chen2025imitate} applies Style Preference Optimization to align a scoring model with machine writing styles and then computes style-conditional probability curvature for detecting MGT. DetectAnyLLM~\cite{fu2025detectanyllm} instead fine-tunes a statistical scoring model with LoRA and uses discrepancy-based discriminative learning to push scores toward fixed class-specific targets. In contrast, DR-Detect formulates detection as constrained distributionally robust optimization over separate KL uncertainty sets for HWT and MGT, minimizing the worst-case surrogate false-negative risk subject to an upper bound on the worst-case surrogate false-positive risk.

\subsection{MGTD Benchmarks}
Benchmarks for machine-generated text detection (MGTD) have expanded to capture variation in text sources, writing processes, and subsequent modifications. HC3~\cite{guo2023close} pairs human and ChatGPT answers, while M4~\cite{wang-etal-2024-m4} introduces multilingual evaluation and RAID~\cite{dugan-etal-2024-raid} incorporates diverse generators and attack conditions. To reflect the use of LLMs in text editing, MIRAGE~\cite{fu2025detectanyllm} constructs paired generation, polishing, and rewriting tasks from human originals, and DetectRL-X~\cite{wu-etal-2026-detectrl} extends evaluation across languages, domains, editing operations, and attacks, including human–AI collaborative text. C-ReD~\cite{qing2026CReD} focuses on realistic Chinese prompts, while C-HAT-Bench~\cite{yang2026chatbench} examines Chinese human–AI collaborative writing. RACE~\cite{li-etal-2026-beyond-final} models the distinct roles of creators and editors for fine-grained MGTD. MultiGhostBench~\cite{greco2026multighostbench} studies multilingual long-form generation and authorship attribution under distribution shift, whereas TSM-Bench~\cite{quaremba2026tsmbench} situates detection within Wikipedia editing workflows. Recent evaluations~\cite{shen2026rethinking} show that a standard RoBERTa can match specialized detectors yet remains vulnerable to domain and generator shifts. Together, these studies highlight the importance of evaluating detectors beyond a single source or writing process. M3GT-Bench unifies these evaluation dimensions into a single framework spanning four languages, six domains, and 17 generators from eight model families, with three writing tasks, five text-length settings, and four types of attack.

\section{Method}

As illustrated in Figure~\ref{fig2}, DR-Detect consists of robust training and text detection. During training, discrepancy scores are used to compute class-specific losses for HWT and MGT. KL-constrained inner maximization yields their worst-case risks, which define the CDRO objective: minimizing the robust surrogate false-negative risk subject to a constraint on the robust surrogate false-positive risk. Primal–dual updates then optimize the detector under this objective. During detection, input texts are classified as HWT or MGT based on their discrepancy scores.

\subsection{Problem Formulation}
Let $\mathcal{D}=\{(x_i^h,x_i^m)\}_{i=1}^{N}$, where $x_i^h$ denotes HWT and $x_i^m$ denotes MGT. We learn a scoring model $f_\theta$ with an associated detection score $d_\theta(x)$ and a decision threshold $t$, defining the detector as:

\begin{equation}
g_{\theta,t}(x)=\mathbb{I}[d_\theta(x)>t].
\label{eq:detector}
\end{equation}

\noindent where $g_{\theta,t}(x)=1$ identifies MGT; otherwise, the text is classified as HWT. Let $P_h^0$ and $P_m^0$ denote the nominal training distributions of HWT and MGT, respectively. Because deployed systems encounter texts from different languages, generators, and domains, the deployment distributions may deviate from these nominal distributions. Our goal is to learn a detector that maintains strong detection performance under this distributional uncertainty.

\subsection{Preliminaries}

\noindent \textbf{Probability discrepancy.}
Given a text $x$, a scoring model $f_\theta$, and a perturbation model $q_\phi$, the probability discrepancy is defined as:

\begin{equation}
d(x,f_\theta,q_\phi)=\log f_\theta(x)-\mathbb{E}_{\tilde{x}\sim q_\phi(\cdot\mid x)}\left[\log f_\theta(\tilde{x})\right],
\label{eq:discrepancy}
\end{equation}

\noindent where $\tilde{x}$ is a perturbed text sampled from $q_\phi(\cdot\mid x)$. This statistic measures the difference between the log-probability of the original text and the expected log-probability of its perturbations under the scoring model. It is useful for detection because HWT and MGT often respond differently to perturbations, producing discrepancy scores that help distinguish their sources.

Directly evaluating $\log f_\theta(\tilde{x})$ requires computing autoregressive probabilities at each position using the perturbed prefix $\tilde{x}_{<i}$. To reduce this cost, Fast-DetectGPT~\cite{bao2023fast} fixes the original prefixes $x_{<i}$ and uses the conditional approximations:

\begin{equation}
f_\theta(\tilde{x}\mid x):=\prod_{i=1}^{T}f_\theta(\tilde{x}_i\mid x_{<i}),\qquad
q_\phi(\tilde{x}\mid x):=\prod_{i=1}^{T}q_\phi(\tilde{x}_i\mid x_{<i}).
\label{eq:conditional}
\end{equation}

\noindent where $f_\theta(\tilde{x}\mid x)$ is a conditional approximation to the original autoregressive probability $f_\theta(\tilde{x})$, rather than an equivalent factorization. Each resampled token $\tilde{x}_i$ is evaluated under the original prefix $x_{<i}$ instead of the perturbed prefix $\tilde{x}_{<i}$. The token predictive distributions from a single forward pass can be reused for both perturbation sampling and conditional probability computation, avoiding repeated evaluation of the full autoregressive chain.

The conditional probability discrepancy is then standardized as:
\begin{equation}
d_c(x,f_\theta,q_\phi)=\frac{\log f_\theta(x\mid x)-\widetilde{\mu}}{\widetilde{\sigma}},
\label{eq:standardized}
\end{equation}

where

\begin{equation}
\widetilde{\mu}=\mathbb{E}_{\tilde{x}\sim q_\phi(\cdot\mid x)}\left[\log f_\theta(\tilde{x}\mid x)\right],
\label{eq:mean}
\end{equation}

\begin{equation}
\widetilde{\sigma}^{2}=\mathbb{E}_{\tilde{x}\sim q_\phi(\cdot\mid x)}\left[\left(\log f_\theta(\tilde{x}\mid x)-\widetilde{\mu}\right)^2\right].
\label{eq:variance}
\end{equation}
The score measures the standardized deviation of the original text's conditional log-probability from the resampling distribution. With the original prefixes fixed, the required statistics can be computed from the token predictive distributions at each position, without repeatedly evaluating full autoregressive probability chains.

\noindent \textbf{Distributionally robust optimization.}
Empirical risk minimization optimizes the average loss under a nominal empirical distribution, although the deployment distribution may differ from the training distribution. Distributionally robust optimization (DRO) instead defines an uncertainty set around the nominal distribution and minimizes the worst-case risk within that set to improve robustness to distribution shift~\cite{duchi2020learningmodelsuniformperformance, xu2025robust}. For a nominal distribution $P^0$, the KL uncertainty set is:
\begin{equation}
\mathcal{U}_\rho(P^0)=\left\{Q:D_{\mathrm{KL}}(Q\|P^0)\leq\rho\right\},
\label{eq:klset}
\end{equation}
where $\rho\geq0$ controls the allowable deviation from $P^0$. The corresponding robust objective is:
\begin{equation}
\min_\theta\sup_{Q\in\mathcal{U}_\rho(P^0)}\mathbb{E}_{x\sim Q}[\ell(x;\theta)].
\label{eq:dro}
\end{equation}
The inner maximization seeks the distribution most adverse to the current model within the KL constraint, increasing the influence of high-loss examples. We apply this framework to MGTD, modeling uncertainty separately for HWT and MGT.

\subsection{CDRO Objective}
We use the same model for scoring and resampling, setting $q_\phi=f_\theta$, and write $d_\theta(x)=d_c(x,f_\theta,f_\theta)$. Whereas DetectAnyLLM~\cite{fu2025detectanyllm} fits the discrepancy scores of the two classes to fixed targets, CDRO defines smooth surrogate false-positive and false-negative losses based on each score's position relative to the decision threshold $t$:
\begin{equation}
\ell_h(x;\theta,t)=\frac{\softplus(d_\theta(x)-t)}{\log 2},
\label{eq:humanloss}
\end{equation}
\begin{equation}
\ell_m(x;\theta,t)=\softplus(t+m-d_\theta(x)),
\label{eq:machineloss}
\end{equation}
where $\softplus(z)=\log(1+e^z)$ and $m\geq 0$ is a margin. These losses encourage HWT scores to fall below $t$ and MGT scores to exceed $t+m$, respectively, providing differentiable surrogates for the two types of detection errors.

The losses above quantify errors on individual examples. To account for the effect of distribution shift on aggregate detection risk, we define separate KL uncertainty sets around the nominal human and machine distributions and consider the worst-case expected loss within each set. For $c\in\{h,m\}$, let
\begin{equation}
\mathcal{U}_c=\left\{Q_c:D_{\mathrm{KL}}(Q_c\|P_c^0)\leq\rho_c\right\},
\label{eq:classset}
\end{equation}
and define the corresponding robust risk as:
\begin{equation}
R_c(\theta,t)=\sup_{Q_c\in\mathcal{U}_c}\mathbb{E}_{x\sim Q_c}\left[\ell_c(x;\theta,t)\right].
\label{eq:classrisk}
\end{equation}
where the radii $\rho_h$ and $\rho_m$ control the degree of robustness for HWT and MGT, respectively. This class-conditional formulation allows independent worst-case reweighting: the human side emphasizes examples prone to false positives, while the machine side emphasizes examples that are difficult to detect.

CDRO minimizes the robust false-negative risk subject to a constraint on the robust false-positive risk:
\begin{equation}
\min_{\theta,t}R_m(\theta,t)\quad\text{s.t.}\quad R_h(\theta,t)\leq\alpha,
\label{eq:constrained}
\end{equation}
where $\alpha\in(0,1)$ is the constraint level on the human-side robust surrogate risk. The two error types thus play different roles: the machine-side risk serves as the objective, while the human-side risk acts as the constraint. Appendix~\ref{app:error-bounds} establishes upper bounds on the worst-case false-positive and false-negative rates in terms of the corresponding robust surrogate risks.

To solve Equation~\eqref{eq:constrained}, we introduce a nonnegative Lagrange multiplier $\lambda$:
\begin{equation}
\mathcal{L}(\theta,t,\lambda)=R_m(\theta,t)+\lambda\left(R_h(\theta,t)-\alpha\right).
\label{eq:lagrangian}
\end{equation}

The multiplier adapts to violations of the human-side risk constraint, balancing MGTD against false-positive control.

\subsection{Optimization Algorithm}
\textbf{KL-Constrained Inner Maximization.} As illustrated in Figure~\ref{fig2}(a), training alternates between worst-case reweighting within each batch and primal–dual updates. Evaluating the Lagrangian in Equation~\eqref{eq:lagrangian} requires the robust risks $R_h$ and $R_m$. With only finite samples available, we construct empirical uncertainty sets over the current batch and compute batch-level robust risks. Suppose a batch contains $B\geq 2$ text pairs, yielding $B$ examples per class. Let $u=(1/B,\ldots,1/B)$ denote the uniform weights and let $\Delta_B=\{q\in\mathbb{R}^B:q_i\geq 0,\sum_{i=1}^{B}q_i=1\}$ be the probability simplex. For $c\in\{h,m\}$, the batch-level robust risk is:
\begin{equation}
\widehat{R}_c=\max_{\substack{q\in\Delta_B\\D_{\mathrm{KL}}(q\|u)\leq\rho_c}}\sum_{i=1}^{B}q_i\ell_{c,i},
\label{eq:batchrisk}
\end{equation}
where $\ell_{c,i}$ is the loss of the corresponding example. This optimization assigns greater weight to high-loss examples while constraining the deviation from uniform weighting.

For nonconstant losses, suppose $K$ examples attain the maximum loss. When $0<\rho_c<\log(B/K)$, the optimal weights take the exponential form:
\begin{equation}
q_{c,i}^{*}=\frac{\exp(\ell_{c,i}/\eta_c^*)}{\sum_{j=1}^{B}\exp(\ell_{c,j}/\eta_c^*)},
\label{eq:weights}
\end{equation}
where $\eta_c^*>0$ is the dual temperature associated with the KL constraint, determined by the current losses and robustness radius. We perform one-dimensional bisection over the inverse temperature $a_c=1/\eta_c$ to satisfy $D_{\mathrm{KL}}(q_c^*\|u)=\rho_c$. When the radius is zero or the losses are constant, we use uniform weights. When $\rho_c\geq\log(B/K)$, we distribute weight uniformly over the examples attaining the maximum loss. Appendix~\ref{app:optimization} provides the dual derivation and the basis for this procedure.

\noindent \textbf{Primal--dual updates.}
Given the worst-case weights for both classes, we compute $\widehat{R}_c=\sum_{i=1}^{B}q_{c,i}^{*}\ell_{c,i}$ and form the batch-level Lagrangian:
\begin{equation}
\widehat{\mathcal{L}}=\widehat{R}_m+\lambda\left(\widehat{R}_h-\alpha\right).
\label{eq:batchlagrangian}
\end{equation}

By the envelope property of the optimal value function, when the sample losses satisfy the requisite differentiability conditions and the optimal weights are unique, the robust-risk gradient is:
\begin{equation}
\nabla_{\theta,t}\widehat{R}_c=\sum_{i=1}^{B}q_{c,i}^{*}\nabla_{\theta,t}\ell_{c,i}.
\label{eq:gradient}
\end{equation}

Thus, computing the risk gradient does not require differentiating through the optimal weights. Appendix~\ref{app:optimization} provides the theoretical justification and discusses nonunique solutions. In practice, we treat the numerically computed weights as constants, backpropagate through Equation~\eqref{eq:batchlagrangian}, and update the scoring model and decision threshold. We then perform projected ascent on the multiplier using the human-side risk from the same batch, evaluated before the parameter update:
\begin{equation}
\lambda_{k+1}=\left[\lambda_k+\gamma_\lambda\left(\widehat{R}_{h,k}-\alpha\right)\right]_+,
\label{eq:dualupdate}
\end{equation}
where $[z]_+=\max(z,0)$ and $\gamma_\lambda$ is the multiplier learning rate. When the human-side risk exceeds the constraint level, the multiplier increases, strengthening false-positive control in subsequent updates.

\begin{figure*}[ht!]
  \centering
  \includegraphics[width=\linewidth]{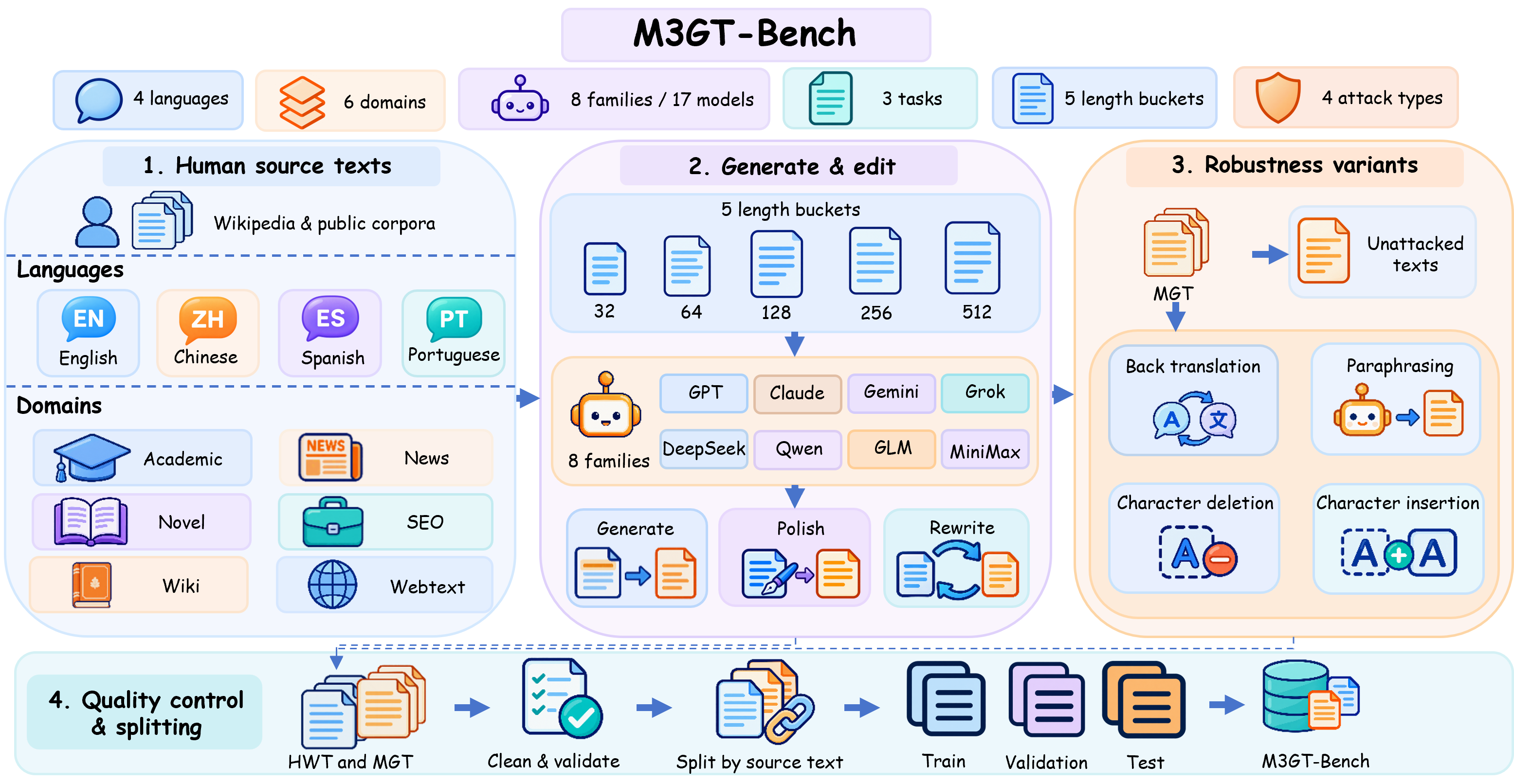}
  \caption{Construction of M3GT-Bench. HWT is collected across languages and domains, grouped by length, and used as input to models from multiple families for generation, polishing, and rewriting. Each output is paired with its human original, and selected outputs undergo attacks to create post-processed variants. After cleaning and validity checks, the data are divided into training, validation, and test sets. Blue and orange denote HWT and MGT, respectively.}
  \label{fig3}
\end{figure*}

\section{M3GT-Bench}

Figure~\ref{fig3} outlines the construction of M3GT-Bench. We first collect HWT across languages and domains and assign them to length buckets. These texts serve as inputs for generation, polishing, and rewriting by multiple models, with each output paired with its human original. Attacks are then applied to selected outputs to produce post-processed variants while retaining links to their source samples. After cleaning and validity checks, the data are partitioned into training, validation, and test sets. The resulting benchmark supports evaluation across languages, domains, generators, tasks, text lengths, and attack conditions.

\begin{table*}[htbp!]
\centering
\caption{Comparison of M3GT-Bench with existing MGTD benchmarks. "Size" denotes the number of test samples. "Real-world" summarizes coverage of domains, generators, attacks, text lengths, writing tasks, and languages. "LLM families" indicates the generator families represented. \cmark{} and \xmark{} indicate whether each benchmark covers the corresponding dimension.}
\label{tab:benchmark-comparison}
\resizebox{\textwidth}{!}{%
\begin{tabular}{l| c | c c c c c c | c c c c c c c c}
\toprule
\multirow{2}{*}{\textbf{Benchmark}} 
& \multirow{2}{*}{\textbf{Size}} 
& \multicolumn{6}{c|}{\textbf{Real-world}} 
& \multicolumn{8}{c}{\textbf{LLM families}} \\
& & \textbf{Multi-domain} & \textbf{Multi-generator} & \textbf{Multi-attack} & \textbf{Multi-length} & \textbf{Multi-task} & \textbf{Multilingual} 
& \textbf{GPT} & \textbf{Claude} & \textbf{Gemini} & \textbf{Grok} & \textbf{DeepSeek} & \textbf{Qwen} & \textbf{GLM} & \textbf{MiniMax} \\
\midrule
TuringBench~\cite{uchendu-etal-2021-turingbench}  & 40K       & \cmark & \cmark & \xmark & \xmark & \xmark & \xmark & \cmark & \xmark & \xmark & \xmark & \xmark & \xmark & \xmark & \xmark \\
HC3~\cite{guo2023close}          & 85K       & \cmark & \xmark & \xmark & \xmark & \xmark & \cmark & \cmark & \xmark & \xmark & \xmark & \xmark & \xmark & \xmark & \xmark \\
M4~\cite{wang-etal-2024-m4}           & 24K       & \cmark & \cmark & \xmark & \cmark & \xmark & \cmark & \cmark & \xmark & \xmark & \xmark & \xmark & \xmark & \xmark & \xmark \\
MAGE~\cite{li-etal-2024-mage}         & 29K       & \cmark & \cmark & \cmark & \cmark & \xmark & \xmark & \cmark & \xmark & \xmark & \xmark & \xmark & \xmark & \xmark & \xmark \\
RAID~\cite{dugan-etal-2024-raid}         & 628K      & \cmark & \cmark & \cmark & \xmark & \xmark & \xmark & \cmark & \xmark & \xmark & \xmark & \xmark & \xmark & \xmark & \xmark \\
DetectRL~\cite{wu2024detectrl}     & 134K      & \cmark & \cmark & \cmark & \cmark & \xmark & \xmark & \cmark & \cmark & \xmark & \xmark & \xmark & \xmark & \xmark & \xmark \\
HART~\cite{bao2025decoupling}         & 16K       & \cmark & \cmark & \cmark & \xmark & \cmark & \cmark & \cmark & \cmark & \cmark & \xmark & \xmark & \cmark & \xmark & \xmark \\
MIRAGE~\cite{fu2025detectanyllm}       & 93K       & \cmark & \cmark & \xmark & \xmark & \cmark & \xmark & \cmark & \cmark & \cmark & \cmark & \cmark & \cmark & \xmark & \xmark \\
DetectRL-X\cite{wu-etal-2026-detectrl}   & 1{,}152K  & \cmark & \cmark & \cmark & \cmark & \cmark & \cmark & \cmark & \xmark & \cmark & \xmark & \cmark & \cmark & \xmark & \xmark \\
M3GT-Bench   & 63K       & \cmark & \cmark & \cmark & \cmark & \cmark & \cmark & \cmark & \cmark & \cmark & \cmark & \cmark & \cmark & \cmark & \cmark \\
\bottomrule
\end{tabular}%
}
\end{table*}

\subsection{Dataset Construction}
\textbf{Languages and Domains.}
M3GT-Bench includes English, Chinese, Spanish, and Portuguese, with human originals collected from Wikipedia and other public text corpora. Based on corpus provenance, we organize texts into six categories: academic, news, novel, business and search engine optimization (SEO), wiki, and webtext. These categories span a range of topics and writing styles. For categories assigned through topic mapping, we retain the original corpus provenance to distinguish topic labels from textual genres.

\vspace{0.1cm}
\noindent \textbf{Text Length.}
As shown in Figure~\ref{fig3}, we group human originals into five target length buckets (32, 64, 128, 256, and 512 tokens) before generation to examine the effect of source text length on detection performance. Each original is assigned to a single bucket and used for generation, polishing, and rewriting, with the target output length determined by its bucket. Bucket labels refer to source text length, while actual output lengths are recorded separately to distinguish source-length conditions from realized output lengths. 

\vspace{0.1cm}
\noindent \textbf{Generators.}
As summarized in Table~\ref{tab:benchmark-comparison}, M3GT-Bench includes 17 generators from eight model families: GPT, Claude, Gemini, Grok, DeepSeek, Qwen, GLM, and MiniMax. This coverage enables systematic comparisons of detection performance both across model families and across versions within a family. Evaluating these generators under a common evaluation protocol allows us to examine whether detection performance generalizes across text sources or depends on characteristics specific to individual generators.

\vspace{0.1cm}
\noindent \textbf{Generation and Editing Tasks.}
We define three tasks: Generate, Polish, and Rewrite. For Generate, the model receives an opening segment of the human original and is instructed to produce a new text beginning with that segment. For Polish, the model receives the complete original and refines its wording while preserving its meaning and details. For Rewrite, the model receives the original and is instructed to express the content in different wording while retaining its meaning and details. Each task uses prompt templates in the corresponding language, and each output is paired with its human original. Human originals are labeled as negative, while generated, polished, and rewritten texts are labeled as positive, enabling evaluation across different forms of generation and editing.

\vspace{0.1cm}
\noindent \textbf{Attacks.}
We retain unattacked MGT and select a subset of outputs from all three tasks to construct attacked variants for evaluating detector robustness, allocating quotas by language, task, and attack type. Each selected output undergoes a single attack. We use four attacks: back translation, paraphrasing, character deletion, and character insertion. The first two modify how the content is expressed, while the latter two introduce local character perturbations.

\vspace{0.1cm}
\noindent \textbf{Quality Control and Data Splitting.}
We automatically clean model outputs by removing empty or excessively short texts and those identical to their human originals, and by stripping reasoning tags along with their enclosed content. For unattacked samples, we additionally filter out recognizable refusals and outputs with anomalous lengths. For attacked samples, we check basic validity and verify that each attack modifies the input text. We then partition the cleaned data into training, validation, and test sets, keeping each human original and all its derivatives in the same split. Finally, we check for exact duplicates of human originals across splits.

\subsection{Evaluation Metrics}
We evaluate detection performance using the area under the ROC curve (AUROC) and the true-positive rate at a false-positive rate of 5\% (TPR@5\%). AUROC measures the overall ability of detection scores to distinguish HWT from MGT across decision thresholds. TPR@5\% measures the proportion of MGT correctly identified when 5\% of HWT is incorrectly classified as MGT.

\section{Experiments}

\subsection{Experimental Setup}
\noindent \textbf{Implementation Details.}
We use EleutherAI GPT-Neo-2.7B~\cite{black2021gpt} as the scoring model and compute log-probability discrepancy scores from its output logits. The model is trained with AdamW using a learning rate of $1\times10^{-4}$. We apply LoRA with rank $r=8$, scaling factor $\alpha_{\mathrm{LoRA}}=32$, and dropout $0.1$. Both the human-side and machine-side KL robustness radii $\rho_c$ are set to $0.1$. The learning rates for the decision threshold and Lagrange multiplier are both $0.01$, and the constraint level is set to $\alpha=0.05$.

The training set contains 2,000 polished text pairs, with 500 pairs in each of four languages: English, Chinese, Spanish, and Portuguese. The validation set contains 600 pairs. We train for 5 epochs with a maximum input length of 2,048 tokens on a single NVIDIA RTX A6000 GPU with 48 GB of memory. All experiments use a random seed of 42 for reproducibility. For fair comparisons, all training-based methods share these training settings, and discrepancy-based training methods use the same scoring backbone.

\vspace{0.1cm}
\noindent \textbf{Baselines.}
We compare DR-Detect with statistical zero-shot detectors and training-based detectors. The statistical methods include Log-Likelihood~\cite{solaiman2019release}, Log-Rank~\cite{ippolito2019automatic}, LRR~\cite{su2023detectllm}, and Entropy~\cite{gehrmann-etal-2019-gltr}, which derive scores directly from LLM probability distributions, as well as DetectGPT~\cite{mitchell2023detectgpt}, NPR~\cite{su2023detectllm}, and Fast-DetectGPT~\cite{bao2023fast}, which use perturbations, probability discrepancies, or token-level statistics. For methods requiring proxy language models, we use the configurations specified in the experimental setup and compute detection scores on the same evaluation data.

The training-based baselines include RoBERTa-Base and RoBERTa-Large~\cite{liu2019roberta}, ImBD~\cite{chen2025imitate}, RF~\cite{ma-etal-2026-zero}, and DetectAnyLLM~\cite{fu2025detectanyllm}. The RoBERTa models serve as supervised classifiers, while ImBD adapts a scoring model through preference-based optimization. RF trains a random forest classifier on temperature-sensitivity features, and DetectAnyLLM adapts discrepancy scores toward class-specific targets. All training-based baselines use the same training data and data splits to ensure consistent conditions across baseline comparisons.

\subsection{Main Results}
\begin{table*}[t]
\centering
\caption{Detection performance on the Seen-Generator and Unseen-Generator subsets of M3GT-Bench across tasks (Generate, Polish, and Rewrite). These subsets contain outputs from generators seen and unseen during detector training, respectively. All methods except RoBERTa-Base/Large~\cite{liu2019roberta} use GPT-Neo-2.7B~\cite{black2021gpt} as the scoring model. $\diamond$ denotes methods requiring multiple model invocations, and bold indicates the best result.}
\label{tab:main}
\resizebox{\textwidth}{!}{%
\begin{tabular}{l*{12}{r}}
\toprule
\multirow{3}{*}{Methods}  & \multicolumn{6}{c}{Seen-Generator} & \multicolumn{6}{c}{Unseen-Generator} \\
\cmidrule(lr){2-7}\cmidrule(lr){8-13}
& \multicolumn{2}{c}{Generate} & \multicolumn{2}{c}{Polish} & \multicolumn{2}{c}{Rewrite} & \multicolumn{2}{c}{Generate} & \multicolumn{2}{c}{Polish} & \multicolumn{2}{c}{Rewrite} \\
& AUROC & TPR@5\% & AUROC & TPR@5\% & AUROC & TPR@5\% & AUROC & TPR@5\% & AUROC & TPR@5\% & AUROC & TPR@5\% \\
\midrule
Entropy~\cite{gehrmann-etal-2019-gltr} & 0.4183 & 0.0014 & 0.4430 & 0.0087 & 0.4429 & 0.0062 & 0.4423 & 0.0079 & 0.4374 & 0.0093 & 0.4490 & 0.0129 \\
Log-Likelihood~\cite{solaiman2019release} & 0.6055 & 0.1009 & 0.5685 & 0.0643 & 0.5546 & 0.0583 & 0.5478 & 0.0557 & 0.5792 & 0.0554 & 0.5315 & 0.0429 \\
Log-Rank~\cite{ippolito2019automatic} & 0.3879 & 0.0023 & 0.4321 & 0.0096 & 0.4535 & 0.0124 & 0.4541 & 0.0167 & 0.4180 & 0.0110 & 0.4764 & 0.0268 \\
RoBERTa-Base~\cite{liu2019roberta} & 0.4728 & 0.0591 & 0.5561 & 0.1080 & 0.5318 & 0.0841 & 0.4410 & 0.0168 & 0.5523 & 0.1098 & 0.5147 & 0.0734 \\
RoBERTa-Large~\cite{liu2019roberta} & 0.4519 & 0.0551 & 0.5484 & 0.0734 & 0.5370 & 0.0703 & 0.3853 & 0.0446 & 0.5419 & 0.0685 & 0.5049 & 0.0581 \\
LRR~\cite{su2023detectllm} & 0.6067 & 0.0986 & 0.5374 & 0.0768 & 0.4920 & 0.0464 & 0.5230 & 0.0389 & 0.5658 & 0.0764 & 0.4735 & 0.0401 \\
DetectGPT~\cite{mitchell2023detectgpt} $\diamond$ & 0.6925 & 0.2415 & 0.5256 & 0.0754 & 0.5436 & 0.1215 & 0.6636 & 0.2038 & 0.5238 & 0.0650 & 0.5293 & 0.1007 \\
NPR~\cite{su2023detectllm} $\diamond$ & 0.6025 & 0.1534 & 0.5566 & 0.0887 & 0.5459 & 0.1226 & 0.5745 & 0.1463 & 0.5534 & 0.0715 & 0.5259 & 0.0844 \\
Fast-DetectGPT~\cite{bao2023fast} & 0.6245 & 0.1598 & 0.5279 & 0.0547 & 0.4770 & 0.0563 & 0.4672 & 0.0608 & 0.5493 & 0.0525 & 0.4150 & 0.0304 \\
ImBD~\cite{chen2025imitate} & 0.7524 & 0.2859 & 0.8193 & 0.3260 & 0.8938 & 0.4953 & 0.7010 & 0.1645 & 0.7649 & 0.2482 & 0.8659 & 0.4162 \\
RF~\cite{ma-etal-2026-zero} & 0.7113 & 0.2401 & 0.7052 & 0.1792 & 0.6939 & 0.1641 & 0.6833 & 0.1634 & 0.7016 & 0.1547 & 0.6838 & 0.1453 \\
DetectAnyLLM~\cite{fu2025detectanyllm} & 0.8250 & 0.4834 & 0.9242 & 0.5009 & 0.9456 & 0.5783 & 0.7801 & 0.3752 & 0.8913 & 0.3896 & 0.9318 & 0.5070 \\
\midrule
DR-Detect & \textbf{0.8642} & \textbf{0.6000} & \textbf{0.9575} & \textbf{0.7791} & \textbf{0.9828} & \textbf{0.9053} & \textbf{0.8406} & \textbf{0.5396} & \textbf{0.9210} & \textbf{0.6114} & \textbf{0.9741} & \textbf{0.8538} \\
\bottomrule
\end{tabular}}
\end{table*}

\noindent \textbf{Performance on Seen and Unseen Generators.}
Table~\ref{tab:main} shows that DR-Detect achieves the highest AUROC and TPR@5\% across all three tasks on both the Seen-Generator and Unseen-Generator subsets. Compared with DetectAnyLLM, the strongest baseline, DR-Detect improves average AUROC from 0.8983 to 0.9348 on Seen-Generator and from 0.8677 to 0.9119 on Unseen-Generator. The gains are more pronounced at a low false-positive rate: average TPR@5\% rises from 52.09\% to 76.15\% and from 42.39\% to 66.83\%, respectively, corresponding to absolute improvements of 24.1\% and 24.4\%. Rewrite exhibits the largest TPR@5\% gains on both subsets; on Unseen-Generator, DR-Detect reaches 85.38\%, compared with 50.70\% for DetectAnyLLM. Although performance decreases on unseen generators, DR-Detect retains its advantage across all tasks, indicating that its improvements extend beyond generators represented during training. These results support the effectiveness of DR-Detect for MGTD across diverse generator families, particularly when detection must operate at a low false-positive rate.

\begin{table*}[t]
\centering
\caption{Generalization and robustness across six subsets of M3GT-Bench. Cross-Domain, Cross-Generator, and Cross-Language group test pairs by domain, model family, and language, respectively; Cross-Attack and Cross-Length use four attacked subsets and five length buckets, neither of which appears in training; Cross-Task uses the Unseen-Generator subset in Table~\ref{tab:main}, where Generate and Rewrite are tasks unseen during training. Each value is the mean over slices of a subset.}
\label{tab:generalization}
\resizebox{\textwidth}{!}{%
\begin{tabular}{l*{12}{r}}
\toprule
\multirow{2}{*}{Methods} & \multicolumn{2}{c}{Cross-Domain} & \multicolumn{2}{c}{Cross-Generator} & \multicolumn{2}{c}{Cross-Language} & \multicolumn{2}{c}{Cross-Attack} & \multicolumn{2}{c}{Cross-Length} & \multicolumn{2}{c}{Cross-Task} \\
\cmidrule(lr){2-3}\cmidrule(lr){4-5}\cmidrule(lr){6-7}\cmidrule(lr){8-9}\cmidrule(lr){10-11}\cmidrule(lr){12-13}
& AUROC & TPR@5\% & AUROC & TPR@5\% & AUROC & TPR@5\% & AUROC & TPR@5\% & AUROC & TPR@5\% & AUROC & TPR@5\% \\
\midrule
Entropy~\cite{gehrmann-etal-2019-gltr} & 0.4380 & 0.0247 & 0.4350 & 0.0131 & 0.4002 & 0.0209 & 0.6083 & 0.1404 & 0.4802 & 0.0202 & 0.4429 & 0.0100 \\
Log-Likelihood~\cite{solaiman2019release} & 0.5641 & 0.0664 & 0.5603 & 0.0521 & 0.5903 & 0.0518 & 0.3362 & 0.0494 & 0.5267 & 0.0604 & 0.5528 & 0.0513 \\
Log-Rank~\cite{ippolito2019automatic} & 0.4423 & 0.0298 & 0.4439 & 0.0167 & 0.4231 & 0.0207 & 0.6658 & 0.2137 & 0.4765 & 0.0258 & 0.4495 & 0.0182 \\
RoBERTa-Base~\cite{liu2019roberta} & 0.4914 & 0.0521 & 0.5026 & 0.0634 & 0.4895 & 0.0423 & 0.6152 & 0.2318 & 0.4698 & 0.0580 & 0.5027 & 0.0667 \\
RoBERTa-Large~\cite{liu2019roberta} & 0.4796 & 0.0559 & 0.4778 & 0.0556 & 0.4633 & 0.0421 & 0.5424 & 0.1510 & 0.5038 & 0.0526 & 0.4774 & 0.0571 \\
LRR~\cite{su2023detectllm} & 0.5594 & 0.1152 & 0.5929 & 0.1283 & 0.6091 & 0.1121 & 0.4256 & 0.0432 & 0.5041 & 0.0571 & 0.5208 & 0.0518 \\
DetectGPT~\cite{mitchell2023detectgpt} $\diamond$ & 0.5452 & 0.0995 & 0.5737 & 0.1046 & 0.5969 & 0.0871 & 0.3880 & 0.0291 & 0.4925 & 0.0474 & 0.5722 & 0.1232 \\
NPR~\cite{su2023detectllm} $\diamond$ & 0.4944 & 0.0630 & 0.4827 & 0.0494 & 0.4814 & 0.0591 & 0.2924 & 0.0360 & 0.5234 & 0.0761 & 0.5513 & 0.1007 \\
Fast-DetectGPT~\cite{bao2023fast} & 0.5142 & 0.0538 & 0.5199 & 0.0510 & 0.5153 & 0.0469 & 0.3727 & 0.0441 & 0.5036 & 0.0522 & 0.4772 & 0.0479 \\
ImBD~\cite{chen2025imitate} & 0.7644 & 0.2802 & 0.7846 & 0.2835 & 0.7656 & 0.2579 & 0.6549 & \textbf{0.2568} & 0.7439 & 0.2800 & 0.7773 & 0.2763 \\
RF~\cite{ma-etal-2026-zero} & 0.6868 & 0.1626 & 0.6853 & 0.1465 & 0.6863 & 0.1614 & 0.3625 & 0.0844 & 0.6283 & 0.1113 & 0.6965 & 0.1744 \\
DetectAnyLLM~\cite{fu2025detectanyllm} & 0.8643 & 0.4762 & 0.8739 & 0.4528 & 0.8680 & 0.5269 & 0.6405 & 0.1858 & 0.7578 & 0.2465 & 0.8677 & 0.4239 \\
\midrule
DR-Detect & \textbf{0.8906} & \textbf{0.6060} & \textbf{0.9011} & \textbf{0.6073} & \textbf{0.8890} & \textbf{0.6377} & \textbf{0.6986} & 0.2554 & \textbf{0.8206} & \textbf{0.3985} & \textbf{0.9119} & \textbf{0.6683} \\
\bottomrule
\end{tabular}}
\end{table*}

\vspace{0.1cm}
\noindent \textbf{Generalization and Robustness under Distribution Shifts.}
Table~\ref{tab:generalization} shows that DR-Detect achieves the highest AUROC across all six subsets and the highest TPR@5\% in five, demonstrating broad improvements in generalization and robustness. Compared with DetectAnyLLM, the strongest baseline on Cross-Domain, Cross-Generator, and Cross-Language, DR-Detect improves TPR@5\% by absolute margins of 12.98\%, 15.45\%, and 11.08\%, respectively, showing that its benefits extend across multiple sources of distribution shift. The largest gain occurs on Cross-Task, where TPR@5\% increases from 42.39\% to 66.83\%, highlighting its effectiveness across both generation and editing tasks. DR-Detect also leads on Cross-Length, achieving an AUROC of 0.8206 and a TPR@5\% of 39.85\%, exceeding the strongest baseline for each metric by 0.0628 and an absolute margin of 11.85\%, respectively. Under Cross-Attack, DR-Detect achieves the highest AUROC of 0.6986 and a TPR@5\% of 25.54\%, close to the best baseline result of 25.68\% achieved by ImBD. Overall, these results support the effectiveness of the CDRO-based detector across diverse evaluation conditions, with particularly substantial gains in cross-task and cross-generator generalization.

\begin{figure*}[ht!]
  \centering
  \includegraphics[width=\linewidth]{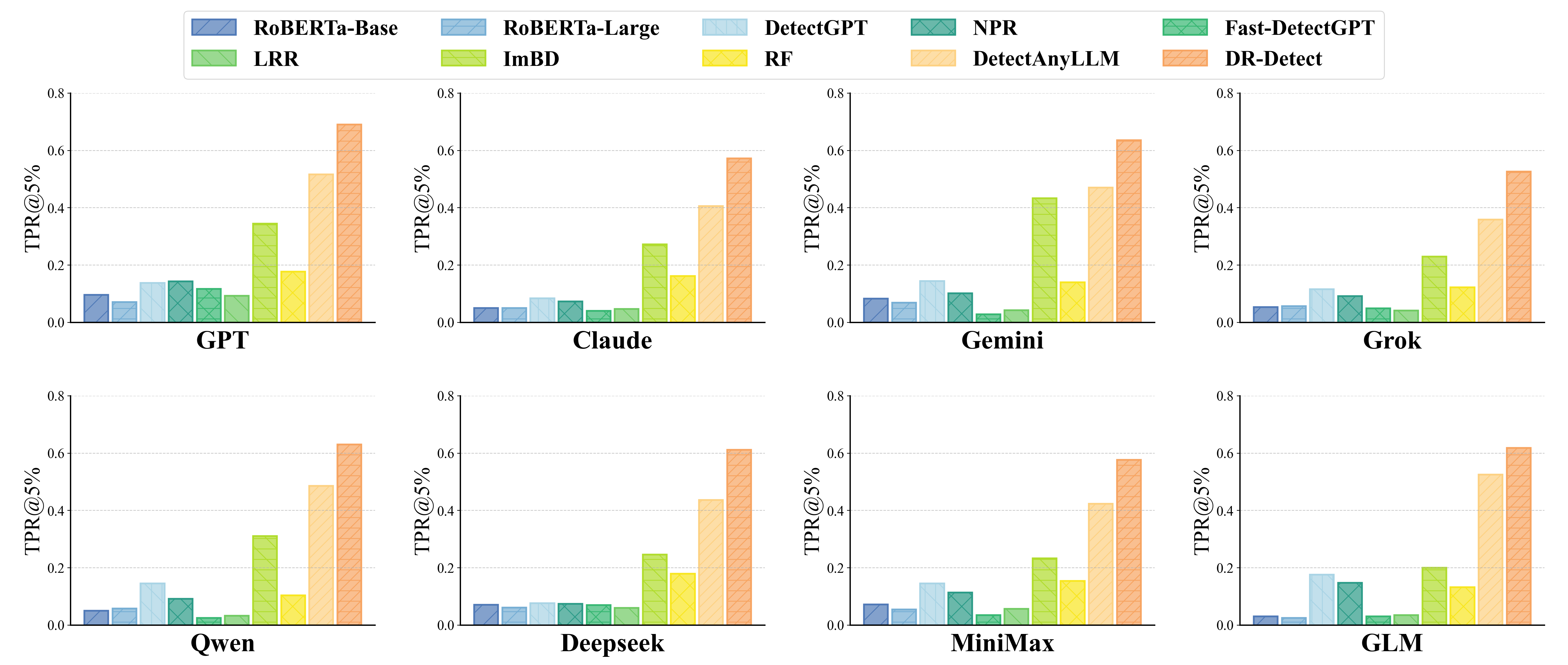}
  \caption{Detection performance across eight LLM families in M3GT-Bench. We compare the TPR@5\% achieved by different detectors for each model family. DR-Detect consistently outperforms the baselines across all eight families.} 
  \label{fig4}
\end{figure*}

\vspace{0.1cm}
\noindent \textbf{Detection Performance across LLM Families.}
As shown in Figure~\ref{fig4}, DR-Detect achieves the highest TPR@5\% across all eight LLM families, indicating that its aggregate advantage is consistently reflected at the family level. DetectAnyLLM remains the strongest baseline across these families, yet DR-Detect maintains a clear margin over it in every comparison. The improvements extend across GPT, Claude, Gemini, and Grok, as well as Qwen, DeepSeek, MiniMax, and GLM, showing that the gains are not concentrated in a small subset of generators. Although absolute performance varies across families, DR-Detect preserves its leading position even on Grok, where its TPR@5\% is lowest. This consistency complements the aggregate results and provides further evidence supporting the effectiveness of DR-Detect across diverse generator families when detection must operate at a low false-positive rate.

\subsection{Ablation Study}
\begin{table}[t!]
\small
\renewcommand{\arraystretch}{1.25}
\setlength{\tabcolsep}{3.5pt}
\caption{Impact of different base scoring models on detection performance. All models are trained on identical data and evaluated on the Generate task of the Unseen-Generator subset in M3GT-Bench. Bold indicates the best result. }
\label{tab:backbones}
\begin{tabular}{l*{6}{r}}
\toprule
\multirow{2}{*}{Method} & \multicolumn{2}{c}{Qwen2-0.5B~\cite{team2024qwen2}} & \multicolumn{2}{c}{GPT-Neo-2.7B~\cite{black2021gpt}} & \multicolumn{2}{c}{GPT-J-6B~\cite{wang2021gpt}} \\
\cmidrule(lr){2-3}\cmidrule(lr){4-5}\cmidrule(lr){6-7}
& AUROC & TPR@5\% & AUROC & TPR@5\% & AUROC & TPR@5\% \\
\midrule
SPO~\cite{chen2025imitate} & 0.6351 & 0.0825 & 0.7010 & 0.1645 & 0.7133 & 0.1764 \\
DDL~\cite{fu2025detectanyllm} & 0.7969 & 0.4097 & 0.7801 & 0.3752 & 0.7311 & 0.4372 \\
CDRO & \textbf{0.8469} & \textbf{0.6020} & \textbf{0.8406} & \textbf{0.5396} & \textbf{0.8486} & \textbf{0.5965} \\
\bottomrule
\end{tabular}
\end{table}

\noindent \textbf{Ablation across Different Scoring Models.}
As shown in Table~\ref{tab:backbones}, CDRO consistently outperforms SPO and DDL on both AUROC and TPR@5\% across all three scoring backbones, indicating that its effectiveness is not tied to a particular base model. Compared with DDL, the strongest baseline across all backbones, CDRO improves AUROC by 0.0500, 0.0605, and 0.1175 on Qwen2-0.5B, GPT-Neo-2.7B, and GPT-J-6B, respectively, alongside absolute TPR@5\% gains of 19.23\%, 16.44\%, and 15.93\%. Notably, CDRO achieves an AUROC of 0.8469 and a TPR@5\% of 60.20\% with Qwen2-0.5B, exceeding both baselines even when they use the larger GPT-J-6B backbone. CDRO also maintains closely matched AUROC values across the three models, ranging from 0.8406 to 0.8486. These results suggest that the constrained robust objective provides consistent benefits across the evaluated scoring models, including a compact backbone, rather than relying solely on increased model capacity.

\begin{table}[t!]
\centering
\small
\renewcommand{\arraystretch}{1.25}
\setlength{\tabcolsep}{4.4pt}
\caption{Sensitivity analysis of the KL robustness radius $\rho$. Subscripts $t$ and $v$ indicate results on the training set and on the Generate task of the Unseen-Generator subset of M3GT-Bench, respectively. AUPR denotes the area under the precision--recall curve. The best result is shown in bold.}
\label{tab:rho}
\begin{tabular}{lrrrrrr}
\toprule
Metric & $\rho=0.001$ & $\rho=0.01$ & $\rho=0.05$ & $\rho=0.1$ & $\rho=0.5$ & $\rho=1$ \\
\midrule
$\mathrm{AUROC}_t$ & 0.9259 & 0.9275 & \textbf{0.9276} & 0.9266 & 0.9275 & 0.9161 \\
$\mathrm{AUPR}_t$ & 0.9202 & 0.9233 & \textbf{0.9252} & 0.9218 & 0.9244 & 0.9149 \\
$\mathrm{AUROC}_v$ & 0.8345 & 0.8317 & 0.8353 & 0.8406 & \textbf{0.8415} & 0.8333 \\
$\mathrm{AUPR}_v$ & 0.8586 & 0.8565 & 0.8608 & 0.8668 & \textbf{0.8738} & 0.8661 \\
\bottomrule
\end{tabular}
\end{table}

\vspace{0.1cm}
\noindent \textbf{Sensitivity to the KL Robustness Radius $\rho$.}
As shown in Table~\ref{tab:rho}, CDRO maintains stable training performance for $\rho$ between 0.001 and 0.5 and achieves its strongest unseen-generator performance at $\rho=0.5$ among the six evaluated radii. On the Generate task of the Unseen-Generator subset, this radius yields an AUROC of 0.8415 and an AUPR of 0.8738, compared with 0.8345 and 0.8586 at $\rho=0.001$. The training metrics peak at $\rho=0.05$, whereas both corresponding evaluation metrics peak at $\rho=0.5$, indicating that the best training performance does not necessarily translate into the strongest generalization. Increasing $\rho$ to 1 reduces the values of all four metrics relative to $\rho=0.5$. These results suggest that a moderate robustness radius can improve generalization to unseen generators while preserving training performance, whereas a larger uncertainty set offers no further benefit in this evaluation. 

\section{Conclusion}
We address generalization and robustness under distribution shift in MGTD through detector design and benchmark construction. We propose DR-Detect, a detection method based on constrained distributionally robust optimization (CDRO), which minimizes the worst-case surrogate false-negative risk while constraining the worst-case surrogate false-positive risk. The objective is optimized through KL-constrained inner maximization and primal–dual updates. We also introduce M3GT-Bench, spanning four languages, six domains, and eight model families, with generation, polishing, and rewriting tasks, five text-length settings, and four types of attack. This benchmark enables systematic evaluation of detector generalization and robustness under diverse distribution shifts. Experiments on M3GT-Bench demonstrate that DR-Detect achieves superior generalization and robustness to existing detectors.

\bibliographystyle{ACM-Reference-Format}
\bibliography{sample-base}

\appendix

\section{Theoretical Analysis of DR-Detect}
\label{app:theory}
\setcounter{equation}{0}
\renewcommand{\theequation}{\thesection.\arabic{equation}}

\subsection{Upper Bounds on FPR and FNR}
\label{app:error-bounds}
This section relates the surrogate losses in Equations~\eqref{eq:humanloss} and~\eqref{eq:machineloss} and the robust risks in Equation~\eqref{eq:classrisk} to the false-positive and false-negative rates. For fixed parameters and threshold $(\theta,t)$, define
\begin{equation}
\operatorname{FPR}_{Q_h}=Q_h(d_\theta(x)>t), \quad
\operatorname{FNR}_{Q_m}=Q_m(d_\theta(x)\leq t).
\label{eq:app-errors}
\end{equation}
Assume that the scoring function is measurable and both robust risks are finite. If $d_\theta(x)>t$, monotonicity of softplus gives
\begin{equation}
\ell_h(x;\theta,t)=\frac{\softplus(d_\theta(x)-t)}{\log 2}
\geq\frac{\softplus(0)}{\log 2}=1.
\label{eq:app-human-pointwise}
\end{equation}
Otherwise, the false-positive indicator is zero and the loss is nonnegative. Thus, $\mathbb{I}[d_\theta(x)>t]\leq\ell_h(x;\theta,t)$ for every $x$. Taking expectations and then the supremum over $\mathcal U_h$ yields
\begin{equation}
\sup_{Q_h\in\mathcal U_h}\operatorname{FPR}_{Q_h}
\leq \sup_{Q_h\in\mathcal U_h}\mathbb E_{Q_h}[\ell_h(x;\theta,t)]
=R_h(\theta,t).
\label{eq:app-human-bound}
\end{equation}
Similarly, a missed machine text satisfies $d_\theta(x)\leq t$, so $t+m-d_\theta(x)\geq m$ and $\ell_m(x;\theta,t)\geq\softplus(m)>0$. Together with nonnegativity of the loss elsewhere, this implies
\begin{equation}
\mathbb{I}[d_\theta(x)\leq t]\leq
\frac{\ell_m(x;\theta,t)}{\softplus(m)}.
\label{eq:app-machine-pointwise}
\end{equation}
Taking expectations and suprema, and using the fact that probabilities cannot exceed one, gives
{\small
\begin{equation}
\sup_{Q_h\in\mathcal U_h}\operatorname{FPR}_{Q_h}
\leq\min\{1,R_h(\theta,t)\},
\sup_{Q_m\in\mathcal U_m}\operatorname{FNR}_{Q_m}
\leq\min\left\{1,\frac{R_m(\theta,t)}{\softplus(m)}\right\}.
\label{eq:app-error-bounds}
\end{equation}
}
These bounds establish a connection between the CDRO surrogate risks and the worst-case false-positive and false-negative rates. If $R_h(\theta,t)\leq\alpha+\varepsilon_h$ for a constraint violation tolerance $\varepsilon_h\geq0$, the worst-case false-positive rate within $\mathcal U_h$ is at most $\min\{1,\alpha+\varepsilon_h\}$. In particular, feasibility of Equation~\eqref{eq:constrained} ensures that the worst-case false-positive rate within $\mathcal U_h$ does not exceed $\alpha$. These bounds apply within the specified uncertainty sets and do not directly guarantee false-positive control on unknown deployment distributions.

\subsection{Worst-Case Distributions and Optimization}
\label{app:optimization}
We derive the optimal weights for Equation~\eqref{eq:batchrisk}, characterize their uniqueness and boundary cases, and justify the gradient in Equation~\eqref{eq:gradient}. The analysis builds on standard DRO dual formulations~\cite{duchi2020learningmodelsuniformperformance, xu2025robust}. Suppressing the class index, let $\ell\in\mathbb R^B$ be a finite loss vector, $B\geq2$, and $u_i=1/B$. Consider
\begin{equation}
R_\rho(\ell)=\max_{\substack{q\in\Delta_B\\D_{\mathrm{KL}}(q\|u)\leq\rho}}q^\top\ell,
\quad\Delta_B=\left\{q\in\mathbb R^B:q_i\geq0,\ \sum_iq_i=1\right\}.
\label{eq:app-inner}
\end{equation}
Here $0\leq\rho<\infty$, logarithms are natural, and $0\log0=0$. The feasible set contains $u$ and is closed in the compact simplex, since $D_{\mathrm{KL}}(q\|u)$ is continuous. Thus, the objective attains its maximum.

\vspace{0.1cm}
\noindent\textbf{Optimal weights and uniqueness.}
For nonconstant losses, let $K$ samples attain the maximum. For $a\geq0$, define $Z(a)=\sum_i e^{a\ell_i}$ and $q_i(a)=e^{a\ell_i}/Z(a)$. Their KL divergence is
\begin{equation}
g(a)=D_{\mathrm{KL}}(q(a)\|u)
=a\mathbb E_{q(a)}[\ell]-\log Z(a)+\log B.
\label{eq:app-temperature}
\end{equation}
Using $q_i'(a)=q_i(a)(\ell_i-\mathbb E_{q(a)}[\ell])$, we obtain $\frac{\mathrm d}{\mathrm da}\log Z(a)=\mathbb E_{q(a)}[\ell]$ and $\frac{\mathrm d}{\mathrm da}\mathbb E_{q(a)}[\ell]=\operatorname{Var}_{q(a)}(\ell)$, yielding
\begin{equation}
g'(a)=a\operatorname{Var}_{q(a)}(\ell).
\label{eq:app-monotonicity}
\end{equation}
For finite $a>0$, positive weights and nonconstant losses imply $g'(a)>0$. Moreover, $g(0)=0$, and as $a\to\infty$, weights converge to $1/K$ on the maximizers and zero elsewhere. Hence,
\begin{equation}
\lim_{a\to\infty}g(a)=\log(B/K).
\label{eq:app-saturation}
\end{equation}
For $0<\rho<\log(B/K)$, continuity and strict monotonicity therefore ensure a unique $a^*>0$ with $g(a^*)=\rho$, justifying bisection over the inverse temperature.

Let $q^*=q(a^*)$. For any feasible $q$, substituting $\log q_i^*=a^*\ell_i-\log Z(a^*)$ gives
\begin{equation}
a^*\big(q^\top\ell-(q^*)^\top\ell\big)
=D_{\mathrm{KL}}(q\|u)-D_{\mathrm{KL}}(q^*\|u)
-D_{\mathrm{KL}}(q\|q^*)\leq0.
\label{eq:app-optimality}
\end{equation}
The inequality follows from $D_{\mathrm{KL}}(q\|u)\leq\rho=D_{\mathrm{KL}}(q^*\|u)$ and KL nonnegativity. Equality requires $q=q^*$, proving optimality and uniqueness. Setting $\eta_c^*=1/a_c^*$ recovers Equation~\eqref{eq:weights} for each class.

\vspace{0.1cm}
\noindent\textbf{Dual representation and boundary cases.}
For $\eta>0$, define $q_{\eta,i}=e^{\ell_i/\eta}/\sum_j e^{\ell_j/\eta}$. Every feasible $q$ satisfies
\begin{equation}
\begin{aligned}
q^\top\ell
&=\eta D_{\mathrm{KL}}(q\|u)
+\eta\log\left(\frac1B\sum_i e^{\ell_i/\eta}\right)\\
&\quad-\eta D_{\mathrm{KL}}(q\|q_\eta)
\leq\eta\rho+\eta\log\left(\frac1B\sum_i e^{\ell_i/\eta}\right).
\end{aligned}
\label{eq:app-dual-bound}
\end{equation}
In the interior regime above, equality holds at $\eta=1/a^*$ and $q=q^*$, establishing
\begin{equation}
R_\rho(\ell)=\inf_{\eta>0}\left\{\eta\rho+
\eta\log\left(\frac1B\sum_i e^{\ell_i/\eta}\right)\right\}.
\label{eq:app-dual}
\end{equation}
This representation extends to the following boundary cases.

When $\rho=0$, only $u$ is feasible, so $R_0(\ell)=B^{-1}\sum_i\ell_i$. The expansion $\log(B^{-1}\sum_i e^{\ell_i/\eta})=\eta^{-1}B^{-1}\sum_i\ell_i+O(\eta^{-2})$ shows that the dual objective approaches this value as $\eta\to\infty$.

For nonconstant losses, let $M$ contain the $K$ maximizers and $u_M$ be uniform on $M$. Weights attaining the maximum loss have support on $M$, where $D_{\mathrm{KL}}(q\|u)=\log(B/K)+D_{\mathrm{KL}}(q\|u_M)$. For $\rho\geq\log(B/K)$, $u_M$ is feasible and attains $\max_i\ell_i$, matching the dual limit as $\eta\to0^+$. At equality, $u_M$ is the unique optimizer; beyond it, uniqueness may fail for $K>1$. We select $u_M$ as in the main text.

If all losses equal $L$, every feasible weight vector attains $L$, and the dual objective $L+\eta\rho$ has infimum $L$. Uniform weights therefore suffice, completing the boundary cases of Equation~\eqref{eq:app-dual}.

\vspace{0.1cm}
\noindent\textbf{Gradients with fixed optimal weights.}
Let $w=(\theta,t)$ and $\mathcal Q_\rho=\{q\in\Delta_B:D_{\mathrm{KL}}(q\|u)\leq\rho\}$, which is compact and independent of $w$. Assume each $\ell_i(w)$ is continuously differentiable near the point of interest, and define
\begin{equation}
\mathcal R(w)=\max_{q\in\mathcal Q_\rho}\sum_iq_i\ell_i(w),
\quad\mathcal Q^*(w)=\operatorname*{arg\,max}_{q\in\mathcal Q_\rho}\sum_iq_i\ell_i(w).
\label{eq:app-value}
\end{equation}
By Danskin's theorem~\cite{danskin1967theory}, for any direction $v$,
\begin{equation}
\mathcal R'(w;v)=\max_{q\in\mathcal Q^*(w)}
\left\langle\sum_iq_i\nabla_w\ell_i(w),v\right\rangle.
\label{eq:app-danskin}
\end{equation}
When the optimizer is unique, this reduces to
\begin{equation}
\nabla_w\mathcal R(w)=\sum_iq_i^*(w)\nabla_w\ell_i(w).
\label{eq:app-gradient}
\end{equation}
Thus, Equation~\eqref{eq:gradient} follows by holding the optimal weights fixed. For nonunique optimizers, Equation~\eqref{eq:app-danskin} remains valid, but an arbitrary optimizer need not yield an ordinary gradient. This identity requires exact inner solutions; training uses approximate weights.

\section{More Details on M3GT-Bench}
\label{app:dataset}

\begin{table}[t!]
\centering
\small
\renewcommand{\arraystretch}{1.35}
\caption{Overview of the generators used to construct M3GT-Bench, organized by model family.}
\label{tab:app-generators}
\begin{tabular}{>{\centering\arraybackslash}m{0.18\columnwidth}>{\centering\arraybackslash}m{\dimexpr0.82\columnwidth-4\tabcolsep\relax}}
\toprule
Series & Models \\
\midrule
GPT & \textbf{gpt-4o-mini}, \textbf{gpt-4o}, \textbf{gpt-5.5}, \textbf{gpt-5.6} \\
Claude & \textbf{claude-opus-4-8}, \textbf{claude-haiku-4-5}, \textbf{claude-sonnet-5} \\
Gemini & \textbf{gemini-3.1-flash-lite}, \textbf{gemini-3-flash-preview}, \textbf{gemini-3.5-flash} \\
Grok & \textbf{grok-4.2-nothinking}, \textbf{grok-4.3}, \textbf{grok-4.5} \\
DeepSeek & \textbf{deepseek-v4-flash} \\
Qwen & \textbf{qwen3.7-plus} \\
GLM & \textbf{glm-5.2} \\
MiniMax & \textbf{MiniMax-M3} \\
\bottomrule
\end{tabular}
\end{table}

\begin{table}[t!]
\centering
\small
\caption{English prompt templates for the Generate, Polish, and Rewrite tasks. The placeholders specify the human original, its opening segment, and the target output length.}
\label{tab:app-prompts}
\begin{tabular}{l p{0.23\columnwidth} p{0.53\columnwidth}}
\toprule
Task & System prompt & User prompt \\
\midrule
Polish & You are a professional writing assistant. & Please polish the following English text, keep all facts, and keep similar length. Output only the polished text. Original: \texttt{\{original\}} \\[3pt]
Rewrite & You are a professional rewriting assistant. & Please rewrite the following English text with different wording and sentence structure, while preserving all facts and meaning. Output only the rewritten text. Original: \texttt{\{original\}} \\[3pt]
Generate & You are a professional English writer. & Write an English article of about \texttt{\{target\}} words, starting exactly with this prefix: ``\texttt{\{prefix\}}'' Output only the generated article. \\
\bottomrule
\end{tabular}
\end{table}

\subsection{Dataset Composition}
M3GT-Bench comprises 71,099 human–machine text pairs organized into 23,455 source groups. The training, validation, and test partitions contain 6,209, 2,068, and 62,822 pairs, respectively. From the training and validation partitions, we use 2,000 and 600 unattacked Polish pairs for training and validation. Across all partitions, Generate, Polish, and Rewrite account for 22,257, 24,001, and 24,841 pairs, respectively, including attack variants and length-bucket records.

\subsection{Generators and Task Prompts}
Table~\ref{tab:app-generators} summarizes the generators used to construct M3GT-Bench across eight model families. Each task combines a system prompt defining the writing role with a user prompt in the source language. Polish and Rewrite use the complete human original, whereas Generate uses an opening segment that the output is instructed to retain. Table~\ref{tab:app-prompts} presents the English prompt templates; corresponding templates are used in Chinese, Spanish, and Portuguese.

\subsection{Post-Processing Attacks}
Each selected machine output undergoes a single attack, with allocation organized by language, task, and attack type; unattacked outputs are retained. Paraphrasing uses Qwen2.5-7B-Instruct with temperature 0.7, top-$p$ 0.9, a 2,048-token input limit, and a default budget of 512 new tokens. Prompts instruct the model to preserve meaning, facts, language, and approximate length. Back translation uses mbart-large-50-many-to-many-mmt with four beams and limits of 512 input and output tokens per translation. Chinese serves as the pivot language for English, while English serves as the pivot for the other languages. Both transformations operate on MGT; semantic equivalence is not verified for individual outputs, and truncation may reduce content coverage. Character insertion and deletion operate on approximately 15\% of content units, selecting at least one unit per text. Units consist of individual Chinese characters and non-Chinese spans for Chinese text, and whitespace-delimited units for other languages. Insertion duplicates a character within each selected unit, whereas deletion randomly removes one character from selected units longer than one character. Outputs unchanged by the attack are discarded.

\subsection{Quality Control and Evaluation Partitions}
We discard empty originals or outputs, remove reasoning content enclosed in \texttt{<think>} tags, and retain outputs containing at least 10 characters that differ from their human originals. Unattacked outputs are additionally screened for recognizable refusal prefixes and output-to-source character-length ratios outside $[0.35,2.5]$ for Polish and Rewrite or $[0.35,10.0]$ for Generate. Attacked outputs undergo basic validity checks and must differ from their pre-attack versions, without the additional refusal and length-ratio filters. We construct fixed-size partitions with seed 42 at the source-group level, identifying groups from source metadata, links, and normalized text prefixes. All associated outputs and attack variants remain in the same partition. We verify that the 23,455 groups are disjoint across partitions and that no exact human-original strings overlap. These automated checks do not establish semantic validity or rule out near-duplicates, translated counterparts, or distinct excerpts from the same document. Seen-Generator and Unseen-Generator are defined by the presence or absence of generator identifiers in the training data; this distinction does not imply separation by model family or underlying model version. Training uses Polish pairs, whereas evaluation covers Generate, Polish, and Rewrite.

\begin{figure*}[ht!]
  \centering
  \includegraphics[width=\linewidth]{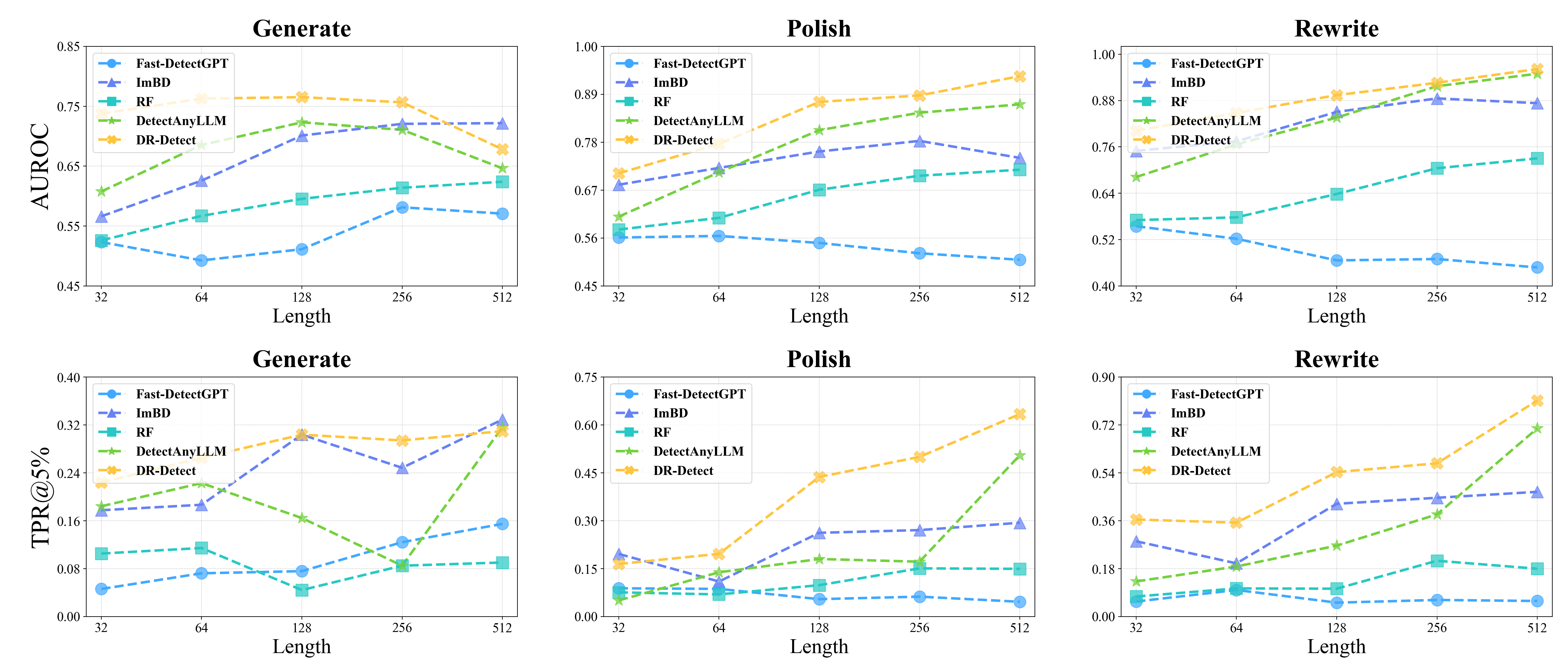}
  \caption{Detection performance across source-length settings on M3GT-Bench for the Generate, Polish, and Rewrite tasks. The top and bottom rows report AUROC and TPR@5\%, respectively. Length denotes the target token count of the human original.} 
  \label{fig5}
\end{figure*}

\section{More Details on Experiment}
\label{app:experiment}
\begin{table}[t!]
\centering
\small
\renewcommand{\arraystretch}{1.25}
\setlength{\tabcolsep}{3.5pt}
\caption{Sensitivity to the human-side robust surrogate risk constraint $\alpha$. Subscripts $t$ and $v$ indicate results on the training set and the Generate task of the Unseen-Generator subset of M3GT-Bench, respectively. Best results are shown in bold.}
\label{tab:alpha}
\begin{tabular}{lrrrrrr}
\toprule
Metric & $\alpha=0.01$ & $\alpha=0.05$ & $\alpha=0.1$ & $\alpha=0.15$ & $\alpha=0.20$ & $\alpha=0.25$ \\
\midrule
$\mathrm{AUROC}_t$ & 0.9267 & 0.9266 & 0.9271 & 0.9279 & \textbf{0.9289} & 0.9275 \\
$\mathrm{AUPR}_t$ & 0.9224 & 0.9218 & 0.9220 & \textbf{0.9239} & 0.9238 & 0.9226 \\
$\mathrm{AUROC}_v$ & 0.8388 & \textbf{0.8406} & 0.8384 & 0.8402 & 0.8383 & 0.8389 \\
$\mathrm{AUPR}_v$ & 0.8652 & \textbf{0.8668} & 0.8652 & 0.8666 & 0.8654 & 0.8661 \\
\bottomrule
\end{tabular}
\end{table}

\begin{table}[ht!]
\centering
\caption{Comparison of inference efficiency on the Generate task of the Unseen-Generator subset of M3GT-Bench.}
\label{tab:efficiency}
\begin{tabular}{lcccc}
\toprule
\multirow{2}{*}{Method}
& \multicolumn{4}{c}{Inference efficiency} \\
& Latency & Throughput & Memory & AUROC \\
\midrule
DetectGPT
& 6460.1 & 0.15 & 23.1GB & 0.6636 \\
ImBD
& \textbf{26.3} & \textbf{38.1} & 15.5GB & 0.7010 \\
DetectAnyLLM
& \textbf{26.3} & \textbf{38.1} & \textbf{10.5GB} & 0.7801 \\
\midrule
DR-Detect
& \textbf{26.3} & \textbf{38.1} & \textbf{10.5GB} & \textbf{0.8406} \\
\bottomrule
\end{tabular}
\vspace{-0.4cm}
\end{table}

\noindent\textbf{Sensitivity to the Risk Constraint $\alpha$.}
Table~\ref{tab:alpha} shows that CDRO maintains stable AUROC and AUPR as $\alpha$ varies from 0.01 to 0.25. On the Generate task of the Unseen-Generator subset, AUROC and AUPR vary by only 0.0023 and 0.0016, respectively, both peaking at $\alpha=0.05$. Training metrics exhibit similarly small variations despite changes in constraint tightness, supporting consistent detection performance across the evaluated constraint levels.

\vspace{0.1cm}
\noindent\textbf{Performance across Source Lengths.}
As shown in Figure~\ref{fig5}, DR-Detect leads in AUROC across all lengths on Polish and Rewrite and from 32 to 256 tokens on Generate. It achieves the highest TPR@5\% on Rewrite at all lengths and on Polish from 64 to 512 tokens. At 512 tokens, its TPR@5\% reaches approximately 63\% and 81\% on Polish and Rewrite, compared with 51\% and 71\% for DetectAnyLLM.

\vspace{0.1cm}
\noindent\textbf{Inference Efficiency.}
Table~\ref{tab:efficiency} shows that DR-Detect matches DetectAnyLLM in latency, throughput, and memory usage while improving the observed AUROC from 0.7801 to 0.8406. It also matches ImBD in latency and throughput while using less memory, and substantially reduces inference latency compared with DetectGPT. These results highlight the favorable balance between detection performance and inference efficiency achieved by DR-Detect.

\begin{table}[t!]
\centering
\small
\renewcommand{\arraystretch}{1.25}
\setlength{\tabcolsep}{2.8pt}
\caption{TPR@5\% across domains of M3GT-Bench. Results are averaged over the Generate, Polish, and Rewrite tasks.}
\label{tab:avg_tpr}
\begin{tabular}{lcccccc}
\toprule
Method         & Academic & News   & Novel  & SEO    & WebText & Wiki   \\
\midrule
Entropy        & 0.0136   & 0.0477 & 0.0349 & 0.0142 & 0.0076   & 0.0299 \\
Log-Likelihood     & 0.0486   & 0.0968 & 0.0873 & 0.0697 & 0.0488   & 0.0472 \\
Log-Rank        & 0.0163   & 0.0694 & 0.0267 & 0.0263 & 0.0129   & 0.0273 \\
RoBERTa-Base   & 0.0388   & 0.0272 & 0.0319 & 0.0472 & 0.1109   & 0.0563 \\
RoBERTa-Large  & 0.0435   & 0.0580 & 0.0599 & 0.0459 & 0.0716   & 0.0564 \\
DetectGPT      & 0.1100   & 0.1192 & 0.0547 & 0.1400 & 0.1078   & 0.1597 \\
NPR            & 0.0942   & 0.1233 & 0.0444 & 0.1191 & 0.0920   & 0.1239 \\
Fast-DetectGPT & 0.0577   & 0.0535 & 0.0882 & 0.0539 & 0.0557   & 0.0693 \\
LRR            & 0.0342   & 0.0463 & 0.0652 & 0.0501 & 0.0775   & 0.0495 \\
ImBD           & 0.2674   & 0.1704 & 0.2854 & 0.3528 & 0.4098   & 0.1957 \\
RF             & 0.1247   & 0.1030 & 0.2854 & 0.1220 & 0.2004   & 0.1402 \\
DetectAnyLLM   & 0.3158   & 0.5035 & 0.5140 & 0.4445 & 0.6109   & 0.4684 \\
\midrule
DR-Detect      & \textbf{0.5886}   & \textbf{0.5823} & \textbf{0.5492} & \textbf{0.5493} & \textbf{0.7642}   & \textbf{0.6027} \\
\bottomrule
\end{tabular}
\end{table}

\vspace{0.1cm}
\noindent\textbf{Performance across Domains.}
Table~\ref{tab:avg_tpr} shows that DR-Detect achieves the highest task-averaged TPR@5\% across all six domains. Compared with DetectAnyLLM, the strongest baseline, the largest absolute gain occurs on Academic, where TPR@5\% rises from 31.58\% to 58.86\%. DR-Detect maintains TPR@5\% above 54\% across domains and reaches 76.42\% on WebText, demonstrating consistent improvements across domains at a low false-positive rate.



\end{document}